\pdfoutput=1
\documentclass[11pt]{article}
\usepackage[margin=1in]{geometry}
\usepackage{amsmath,amssymb,booktabs,graphicx}
\usepackage[numbers,sort&compress]{natbib}
\usepackage{xcolor}
\usepackage{array,longtable}
\usepackage{microtype}
\usepackage[font=small,labelfont=bf]{caption}
\usepackage[colorlinks=true,linkcolor=blue!60!black,citecolor=blue!60!black,urlcolor=blue!60!black]{hyperref}
\newcommand{\R}{\mathbb{R}}

\newcommand{\rms}{\operatorname{RMS}}
\title{Find the Structure, Solve the PDE:\\
Autonomous Reasoning in High Dimensions}
\author{%
  Jianda Du\textsuperscript{1}\qquad
  Youran Sun\textsuperscript{1}\qquad
  Haizhao Yang\textsuperscript{1,2,}\thanks{Corresponding author.}\\[.6em]
  \small\textsuperscript{1}Department of Mathematics\qquad
  \textsuperscript{2}Department of Computer Science\\
  \small University of Maryland, College Park, MD, USA\\[.25em]
  \small\href{mailto:jdu37576@umd.edu}{jdu37576@umd.edu}\quad
  \href{mailto:sun1245@umd.edu}{sun1245@umd.edu}\quad
  \href{mailto:hzyang@umd.edu}{hzyang@umd.edu}%
}
\date{}

\begin{document}
\maketitle
\begin{abstract}
High-dimensional problems often become tractable once the right representation is found, such as a separable product, a cancelling substitution, or an ansatz that collapses a nonlocal term. We develop an autonomous reasoning mechanism for finding such representations and an AI system that implements it. Starting only from the problem statement, with no reference solution values, the system proposes candidate representations, derives a consequence of each that can be checked, such as energies that add across coordinates, and reviews each candidate against the equation and its constraints. Across 34 problems in up to 100 dimensions, including elliptic, transport, nonlinear Schr\"odinger, committor, nonlocal jump, and eigenvalue equations, the system recovers exact formulas or reductions to one-dimensional integrals in all but three cases, and each candidate comes with the argument that produced it. For a 100-dimensional jump-diffusion equation, a quadratic ansatz reduces the jump term to a second moment. For a ten-dimensional double well, the eigenfunctions factor across coordinates, and comparing one-dimensional spectral gaps explains which coordinate carries the first excitation. These representations both solve the problems and explain why they simplify.
\end{abstract}

\section{Introduction}
Solving a high-dimensional partial differential equation (PDE) often begins with choosing the space in which to seek the solution. Sparse grids assume that the solution can be approximated well by sparse combinations of hierarchical basis functions \citep{bungartz2004sparse}, and low-rank tensor methods assume that it can be approximated by a sum of products of lower-dimensional functions \citep{oseledets2011tensor,hackbusch2012tensor,bachmayr2016tensor}. When the assumption holds, the number of unknowns grows far more slowly than the $m^d$ of a full grid with $m$ points per coordinate: as $m(\log m)^{d-1}$ for sparse grids, which keep nearly the accuracy of the full grid for functions with bounded mixed derivatives, and linearly in $d$ for tensor trains of bounded rank. When it fails, the required number of basis functions or the tensor rank grows rapidly. The decisive step is therefore to recognize which structure the solution has, and hence in which space to seek it.

Besides reducing the cost of a computation, a recognized structure can make a reduction exact and can answer questions that a residual check cannot. An eigenvalue problem $Hu=\lambda u$ shows the second point \citep{han2020solving}. Substituting a candidate $\widehat u$ into the equation and finding that $H\widehat u-\widehat\lambda\widehat u$ vanishes shows that $\widehat u$ is an eigenfunction, but not which one: the ground state and every excited state pass the same check. Suppose, however, that $H$ is a sum of operators that each act on a single coordinate of a product domain. Then $H$ has a basis of product eigenfunctions whose eigenvalues are sums of one-dimensional eigenvalues, and the first excited state changes only the factor whose one-dimensional excitation gap is smallest. Recognizing the separation turns a search over functions of many variables into a comparison of one-dimensional gaps, and that comparison identifies the mode.

Exact reductions of this kind also arise in nonlocal and transition problems, where the prescribed boundary or terminal data suggest a form of the solution but only the operator decides whether that form persists. A quadratic terminal condition suggests a quadratic solution of a jump equation but leaves open whether the evolution preserves it; when it does, the compensated jump term depends only on a second moment of the jump distribution \citep{hardwick2025solving}. When the dynamics, domain, and target sets of a transition problem share a symmetry, the committor reduces to a function of one coordinate and can be written as a one-dimensional integral \citep{vanden2006towards,song2025finite}. In both cases the reduction is exact: in the 100-dimensional jump equation studied here (Section~\ref{sec:moment}), the jump integral becomes a single moment, and a committor equation becomes a one-dimensional quadrature.

Finding such a structure requires mathematical reasoning about the equation, and it is usually done by an expert. Most current solvers compute the solution numerically, by fitting or discretization, rather than deriving its form from the equation. Neural solvers minimize a residual or an energy at sampled points \citep{han2018solving,sirignano2018dgm,raissi2019physics,yu2018deep}, and symbolic regression fits expressions to observations \citep{brunton2016discovering,rudy2017data,udrescu2020ai} or to a PDE residual \citep{liang2025finite}. Large language models (LLMs) can also read a problem statement, and recent work uses this ability to propose equation skeletons \citep{shojaee2025llm}, to predict which operators a finite expression should contain \citep{bhatnagar2025equations}, and to design and verify numerical solvers \citep{du2026autonumerics}. In each case the model narrows a search or selects a scheme, while the solution is still obtained by fitting, residual minimization, or discretization. What remains unautomated is deriving the form of the solution from the equation and checking what that form implies, including, for an eigenfunction, why it is the requested mode (Section~\ref{sec:related}).

We develop an autonomous reasoning mechanism for this step and an AI system that implements it with LLM agents. The input to the system is the governing equation, the domain, and the prescribed conditions; it receives no solution values. A proposer agent forms a structural hypothesis, derives a consequence that can be checked, checks it, and keeps, revises, or abandons the hypothesis according to the result. A reviewer agent then rechecks the argument against the equation and conditions (Section~\ref{sec:framework}). One proposer attempt followed by its review forms a \emph{cycle}, recorded as a research state that a tree search, implemented with AutoSR \citep{zhang2026autosr}, can extend in later cycles; all cycles launched for one problem form a \emph{run}. A cycle may end with an explicit formula, an integral that remains to be evaluated, or a reduced problem whose remaining factor is fitted, and the agents act without human input throughout.

To test the mechanism, we draw 34 problems from an extended version of HardNumerics, a collection of important PDE problems from across science and engineering that we compiled during our work on AutoNumerics \citep{du2026autonumerics}, selecting those that admit a structural reduction with a checkable consequence (Section~\ref{sec:setup}). They include spectral and equilibrium calculations, committor probabilities, transport, and nonlocal pricing equations, together with manufactured problems whose solutions are known in closed form; 22 are posed in ten to 100 dimensions. Every reported candidate comes from a single cycle, so the results measure what one proposer derives from the problem statement alone. We separate what each run produced, a candidate and the argument for it, from what we did afterwards: selecting among the archived candidates, classifying the arguments, and checking their consequences. The distinction lets us state, for example, that the separation of the quartic oscillator is exact while its fitted one-dimensional factor is approximate.

Our contributions are as follows.
\begin{itemize}
\item An autonomous reasoning mechanism in which a structural hypothesis, suggested by the operator and its conditions, determines both a candidate representation and a calculation that tests it, and the outcome of the calculation decides whether the hypothesis is kept, revised, or abandoned. An AI system implements the mechanism with proposer and reviewer agents (Section~\ref{sec:framework}).
\item Exact candidates for 31 of 34 problems in up to 100 dimensions, each with a recorded structural argument. The arguments fall into five structural patterns, and each yields a consequence that can be checked (Section~\ref{sec:results}).
\item An evidence trail that separates the candidate's own derivation, the in-run review, and the authors' independent verification, with all reports and verification scripts released (Appendix~\ref{app:provenance}).
\end{itemize}
Section~\ref{sec:related} reviews applications of high-dimensional PDEs, numerical solvers, and symbolic regression. Section~\ref{sec:framework} presents the mechanism and the system, Section~\ref{sec:setup} describes the benchmarks, Section~\ref{sec:results} reports the structural arguments, and Section~\ref{sec:discussion} discusses which reductions are exact and which factors remain fitted.

\section{Related Work}\label{sec:related}
\subsection{Challenges and applications of high-dimensional PDEs}
A tensor grid with $m$ points along each of $d$ coordinates has $m^d$ points, so grid-based solvers become impractical beyond a few dimensions. In applications the dimension is set by the problem rather than chosen. In quantum mechanics and statistical physics, each degree of freedom contributes a coordinate, and the quantity sought may be a particular eigenmode or an equilibrium density \citep{han2020solving}. In stochastic control and derivative pricing, the dimension equals the number of state variables or underlying assets, leading to Hamilton--Jacobi--Bellman and nonlinear Black--Scholes equations \citep{han2018solving}; jump processes add a nonlocal integral term \citep{hardwick2025solving}. In transition path theory, the forward committor gives the probability of reaching one target before another \citep{vanden2006towards}.

Yet the quantity of interest may depend on far fewer variables than the equation has. A radial description is available when the dynamics, domain, and target sets share the requisite symmetry \citep{song2025finite}. In spectral problems, an additive potential separates the Hamiltonian into one-dimensional operators, although the requested mode still determines which factor is excited \citep{han2020solving}. In option pricing, conditioning on the random time change of a variance-gamma process reduces the value of a payoff to a one-dimensional integral \citep{madan1998vg}. Each of these reductions follows from the structure of one particular equation and its data.

\subsection{Numerical solvers in high dimensions}
General-purpose solvers work differently. Each assumes in advance that the problem has a particular property, and it is efficient only when that property holds. Sparse grids require bounded mixed derivatives \citep{bungartz2004sparse}, and low-rank tensor methods require that the solution have small rank in a tensor format such as the tensor train \citep{oseledets2011tensor,hackbusch2012tensor,bachmayr2016tensor}. Backward stochastic methods require a semilinear parabolic equation with a stochastic representation; under that condition they learn gradients along sampled trajectories without constructing a spatial grid \citep{han2018solving}. The Deep Galerkin method \citep{sirignano2018dgm} and physics-informed neural networks \citep{raissi2019physics} require only pointwise access to the equation and data, which makes them broadly applicable to forward and inverse problems; a residual measured at finitely many points, however, gives limited information about its magnitude elsewhere. The Deep Ritz method requires a variational formulation; it then minimizes an energy and avoids direct evaluation of a second-order strong residual \citep{yu2018deep}. These solvers do not check whether a given equation has the assumed property, and they do not look for other structure that would reduce the problem.

Eigenvalue problems add the question of which mode has been found. \citet{han2020solving} learn an eigenfunction and its eigenvalue together; to reach the second eigenpair of a ten-dimensional double well they supply a prior estimate of the eigenvalue, and for a nearly degenerate one-dimensional case they also initialize near the target eigenfunction. For a normalized candidate $v$ and a self-adjoint Hamiltonian $H$, a small $\|(H-\mu)v\|_2$ places $\mu$ close to the spectrum but does not say which eigenvalue $\mu$ approximates. Identifying the mode requires information about the ordering and separation of the eigenvalues.

LLM agents have recently been used to build such solvers. AutoNumerics designs, implements, debugs, and verifies classical numerical schemes from a natural-language description of a PDE, selecting a scheme according to the structural properties of the equation \citep{du2026autonumerics}. There the structure of the equation determines the discretization; here it determines the form of the solution.

\subsection{Symbolic regression}
A different line of work seeks the solution as an explicit expression rather than as numerical values. Symbolic regression searches over expressions whose structure and coefficients must both be chosen. Most methods are data-driven. Sparse identification and PDE-FIND select the terms of a governing law from measurements \citep{brunton2016discovering,rudy2017data}. AI Feynman detects separability and symmetry in a neural network fitted to data and uses them to decompose the search \citep{udrescu2020ai}. LLM-SR uses the scientific knowledge of a language model to propose equation programs whose parameters are then fitted to data \citep{shojaee2025llm}. In these methods, structure is inferred from and judged against observations of the unknown function; for a PDE whose solution is unknown, such observations would first have to be computed.

For forward problems, the finite expression method (FEX) does not require solution data. It represents a candidate solution as an expression tree, searches over its operators with reinforcement learning, and fits its coefficients to a functional of the PDE such as the least-squares residual \citep{liang2025finite}. FEX has been extended to high-dimensional committor problems \citep{song2025finite}, partial integro-differential equations \citep{hardwick2025solving}, oscillatory solutions on complex domains \citep{hardwick2026multiscale}, and TranNet-based function learning \citep{huynh2026finite}. It has also been applied to inverse problems, where finite expressions for governing laws are discovered from observed data \citep{jiang2023fex}, including dynamics on complex networks \citep{song2024fast}.

The expressive power of finite expressions rests on approximation theory for deep networks. Networks with floor and ReLU activations, or with floor, exponential, and step activations, approximate H\"older functions with error bounds that depend polynomially on dimension \citep{shen2021floor,shen2021three}. With a specific continuous activation function constructed for this purpose, width $36d(2d+1)$ and depth 11 suffice for arbitrary uniform accuracy on continuous functions over a $d$-dimensional hypercube \citep{zhang2022deep}, and fixed-size networks with smooth activations also approximate in Sobolev norms \citep{li2026sobolev}. Because such a network is itself a finite composition of elementary operations, finite expressions with $O(d^4)$ operators are dense in the continuous functions on a cube, and H\"older functions can be approximated by finite expressions without the curse of dimensionality \citep{liang2025finite}. For several classes of high-dimensional PDEs, including semilinear heat and Kolmogorov equations, diagonal Black--Scholes equations, and the Laplace Dirichlet problem on a half-space, finite expressions approximate the solution itself at a cost bounded polynomially in the dimension and the reciprocal accuracy, under suitable growth and regularity assumptions \citep{liu2026finite}. As \citet{liang2025finite} note, these results guarantee that a suitable expression exists but not that the search will identify it.

\citet{bhatnagar2025equations} address the search by using a language model to predict, from the symbolic form of a PDE, which operators the expression should contain, and they prove convergence of the projected policy-gradient method to an approximate stationary point. Three questions can thus be separated: whether a compact representation exists, which approximation theory answers; whether an optimizer reaches good coefficients once the operators are chosen, which convergence analysis addresses; and how to find the representation for a particular equation. The third question is where mathematical reasoning enters, and none of the methods above automates it.

A derived structure can remove a difficulty instead of approximating it: in the 100-dimensional jump equation of Section~\ref{sec:moment} the nonlocal term reduces exactly to a second moment, and in the ten-dimensional double well of Section~\ref{sec:doublewell} the excited coordinate follows from one-dimensional gaps without a prior estimate of the eigenvalue. A derivation also states why a representation holds, so its consequences can be checked independently of a residual. Our system lets LLM agents derive the structure from the equation: rather than selecting an expression by its residual, they form a structural hypothesis, derive its consequences, and record a prediction that can be checked, such as a spectral-gap comparison, a moment of the jump law, or a sign fixed by a constraint.

\section{An Autonomous Reasoning Mechanism and Its Implementation}\label{sec:framework}
\begin{figure}[!htb]
\centering
\includegraphics[width=\linewidth]{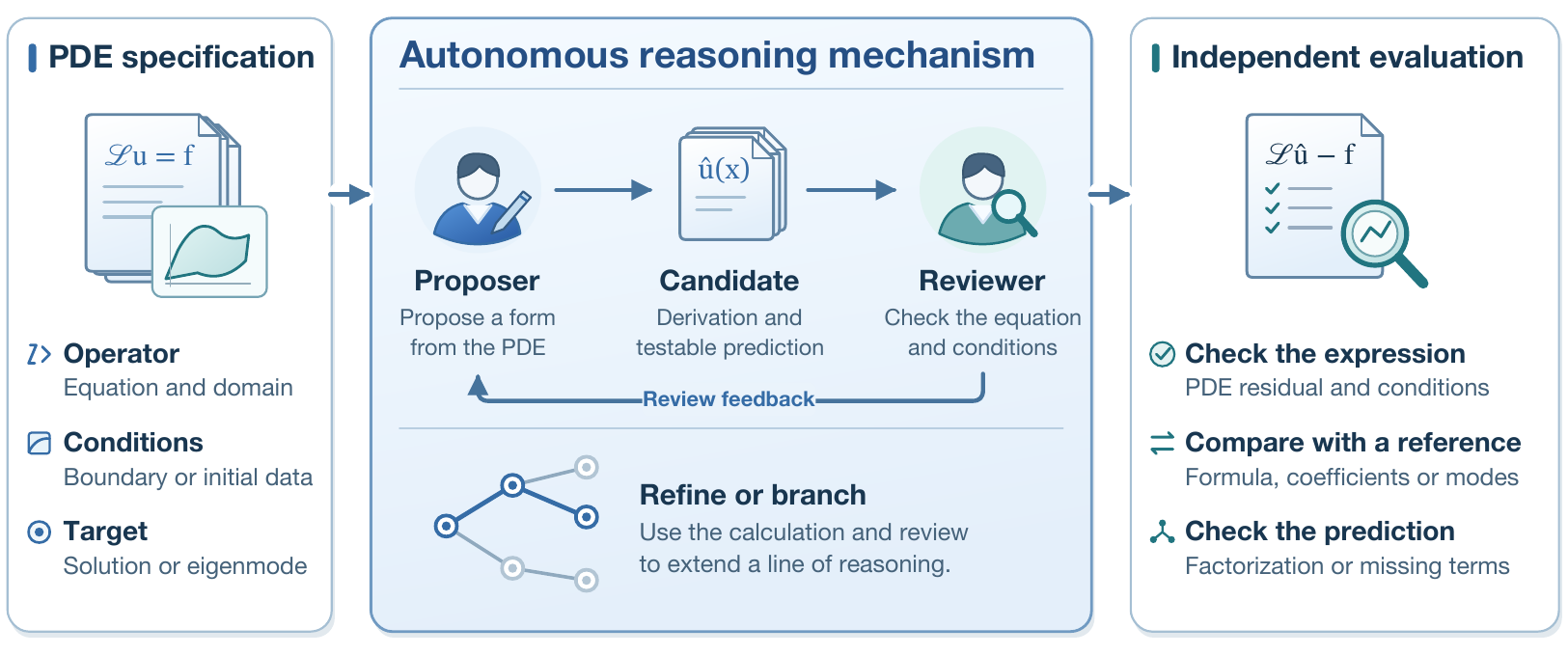}
\caption{A structural hypothesis determines a candidate representation and a calculation that can test it. Within the search, the proposer writes the structural argument and the reviewer checks it against the equation and conditions; both are recorded with the candidate. After the search, the authors evaluate the saved expressions independently and, where available, compare them with reference solutions. Refinement across cycles is part of the design but was not exercised in the reported runs (Section~\ref{sec:selection}).}
\label{fig:autosr-overview}
\end{figure}

The mechanism derives the structure of a solution from the governing equation and its prescribed conditions, and the system carries it out with LLM agents. Each attempt is recorded as a research state that holds a structural hypothesis, the argument and calculations behind it, and its review. Each structural hypothesis addresses a question raised by the PDE: which coordinates can be eliminated, which terms can cancel, or which degrees of freedom remain after imposing a constraint? The hypothesis is then tested by a calculation that it implies, and the outcome decides whether it is kept, revised, or abandoned. Section~\ref{sec:spec} fixes the problem specification that serves as input, Sections~\ref{sec:test} and~\ref{sec:clues} describe the mechanism, and Section~\ref{sec:agents} describes the system that implements it; Figure~\ref{fig:autosr-overview} shows where both sit between the problem specification and our independent evaluation.

\subsection{Problem specification}\label{sec:spec}
For a boundary-value problem, we seek $u:\Omega\rightarrow\R$ satisfying
\begin{equation}
 \mathcal N[u](x)=f(x),\quad x\in\Omega,
 \qquad \mathcal B[u](x)=g(x),\quad x\in\partial\Omega.
\end{equation}
Time-dependent problems additionally specify the time interval and initial or terminal data. For an eigenvalue problem, the unknowns are $(\lambda,u)$, with
\begin{equation}
 \mathcal L[u]=\lambda u,\qquad
 \frac{1}{|\Omega|}\int_\Omega u(x)^2\,dx=1,
 \label{eq:norm}
\end{equation}
where $\mathcal L$ may be nonlinear. The required mode and boundary conditions are part of the input. Equation~\eqref{eq:norm} is the convention for the periodic eigenvalue benchmarks; other eigenvalue problems keep the normalization of their source papers.

\subsection{From a structural hypothesis to a test}\label{sec:test}
A structural hypothesis specifies a family of functions and a reason to try it. Substituting the family into the equation determines which members are admissible. For example, let $H=\sum_i H_i$ on a product domain with boundary conditions that also separate, such as periodicity in each coordinate, with $H_i$ acting on coordinate $i$ alone. If $H_iv_i=E_i v_i$, then
\[
 H\!\left(\prod_i v_i\right)=\left(\sum_i E_i\right)\prod_i v_i.
\]
This identity constructs eigenpairs but does not say which of them is requested. To select the first excitation when each factor has a non-degenerate ground state, write $E_{i,0}$ and $E_{i,1}$ for the lowest two energies of factor $i$. The least possible increase above the product ground energy is $\min_i(E_{i,1}-E_{i,0})$. A unique minimizer identifies the excited coordinate, and a tie means that the first excited eigenvalue is degenerate. Thus the proposed product form specifies both a construction and a separate test of mode ordering.

\subsection{Clues, consequences, and decisions}\label{sec:clues}
The product example follows a pattern that recurs across the problems studied here. A feature of the problem statement suggests a structural hypothesis. The hypothesis implies an identity, a reduced equation, or a spectral property that the solution must have. Checking that consequence decides whether the hypothesis is kept, its \emph{realization} (the specific expression and parameters chosen within the hypothesized family) is revised, or the hypothesis is abandoned. Table~\ref{tab:reasoning} lists the five patterns that account for the arguments reported in Section~\ref{sec:results}.

The decision after a failed test depends on where the failure lies. For a product candidate $\widehat u=\prod_i v_i$ and a proposed energy $\widehat\lambda=\sum_i E_i$, the defect is
\[
 (H-\widehat\lambda)\widehat u
 =\sum_i \big[(H_i-E_i)v_i\big]\prod_{j\ne i}v_j .
\]
When $H$ separates, each term contains the residual of a single one-dimensional factor, so an inaccurate fitted factor appears in its own term, and refining that factor preserves the reduction. If $H$ also contains an interaction term, substitution leaves an additional term that no choice of factors removes, and that term rules out the product. More generally, a residual term that the hypothesis cannot produce, such as a higher moment under a polynomial ansatz, identifies what the hypothesis lacks.

A check can also fail when the residual is small, because the candidate violates a requirement of the problem. Such requirements, including normalization, sign or mass constraints, and the requested mode, are acceptance conditions: a small residual cannot compensate for violating them. Normalization excludes the zero function, which has zero residual for a homogeneous linear equation, and the mode condition excludes eigenfunctions other than the requested one.

\begin{table}[!htb]
\caption{Structural patterns used in the candidate reports. Each row gives the feature of the problem statement that suggests a hypothesis, the consequence that the hypothesis implies, and what a failed check changes.}\label{tab:reasoning}
\small
\setlength{\tabcolsep}{4pt}
\renewcommand{\arraystretch}{1.15}
\begin{tabular}{@{}>{\raggedright\arraybackslash}p{.19\linewidth}>{\raggedright\arraybackslash}p{.15\linewidth}>{\raggedright\arraybackslash}p{.30\linewidth}>{\raggedright\arraybackslash}p{.30\linewidth}@{}}
\toprule
Clue in the problem & Hypothesis & Consequence to check & If the check fails\\
\midrule
Potential is a sum of one-dimensional terms & Tensor product & Energies add; comparing one-dimensional gaps selects the excited coordinate & Refit a factor and keep the separation; an interaction term rules out the product\\
Nonlinearity and potential share a functional form & Exponential or Gaussian substitution & Coefficients match term by term; constraints fix sign and scale & The uncancelled terms show which part of the ansatz is missing\\
Compensated jump operator with polynomial data & Polynomial ansatz & Jump term depends only on low-order moments & A higher moment in the residual calls for a higher-degree ansatz\\
Domain, operator, and data share a symmetry & Radial or axial reduction & Reduced ODE, its integral, and which target set has $q=0$ and which $q=1$ & Remaining coordinates are fitted as a reduced profile\\
Boundary or initial data already give a formula & Extension or characteristic translation & Interior operator reproduces the forcing; the phase is transported & The formula holds only on the boundary or initial slice and must be revised\\
\bottomrule
\end{tabular}
\end{table}

\subsection{Agents, research states, and review}\label{sec:agents}
The system carries out the mechanism with two LLM agents, a proposer and a reviewer, and records each attempt as a research state. It is implemented with AutoSR \citep{zhang2026autosr}, which stores the states and schedules the agents. Each state is recorded in a report with a fixed structure: a one-sentence result, a \emph{Motivation and explanation} section that states the structural hypothesis and the argument for it, a summary of the calculations performed, and links to the supporting artifacts, including code, symbolic and numerical checks, and failed tests. A reviewer block with a score is appended after the proposer has finished the report.

A proposer agent receives the problem statement and forms, tests, and revises a structural hypothesis within a single cycle: it writes and runs code, performs symbolic and numerical checks, and records failed attempts. A separate reviewer agent then reads the problem statement and the report, rechecks the argument and key computations against the equation and the prescribed conditions, including the acceptance conditions of Section~\ref{sec:clues}, and records its diagnosis and score. Keeping the derivation with the expression lets the reviewer, and any later cycle, see whether a failure lies in a fitted factor or in the hypothesis itself.

Across cycles, the states form a tree. A later cycle may extend an earlier state, in which case its proposer also receives the reports on the path from the root, and a progressive-widening tree search uses the review scores to decide which lines to extend (Appendix~\ref{app:search}). In the experiments reported here, every candidate comes from a single cycle started at the root (Section~\ref{sec:selection}); the results therefore measure the reasoning of an individual proposer working from the problem statement alone. Once a run starts, the agents act without further input.

Review within a run is recorded with the candidate and, when the budget allows several cycles in sequence, guides the search; it is distinct from the independent evaluation that we carry out after the search (Section~\ref{sec:eval}). We credit the system with a structural argument only when it appears in the candidate report before the review. Appendix~\ref{app:provenance} describes the records available for this attribution.

\section{Experimental Setup}\label{sec:setup}
\subsection{Benchmark problems}
All instances are drawn from an extended version of HardNumerics,\footnote{Public release: \url{https://huggingface.co/datasets/Hardnumerics/Hardnumerics/tree/main/Hardnumerics}. The 34 specifications used here are released with this paper; see \hyperref[sec:data]{Code and Data Availability}.} a benchmark we compiled during our work on AutoNumerics \citep{du2026autonumerics}. HardNumerics collects important PDE problems from across science and engineering and organizes them by the difficulty they pose to a numerical solver, such as irregular geometry and multiscale dynamics. We instead select problems that admit a structural reduction with a checkable consequence, and we group them by the scientific quantity sought: a spectral mode or equilibrium density, a transition probability, a transported field, or a value under jump dynamics. Manufactured elliptic and nonlinear examples, whose solutions are known in closed form, test whether a proposed substitution is exact. Table~\ref{tab:benchmark-count} gives the original sources and our local adaptations.

The 34 problems form two groups that differ in how many candidates were generated, three per periodic problem and two otherwise, and in how one was selected (Section~\ref{sec:selection}). The ten periodic eigenvalue problems are based on \citet{han2020solving}, with coefficients taken from the authors' implementation.\footnote{\href{https://github.com/frankhan91/BSDEEigen/tree/fb83a1730802dcb47e6e03ae24dfb39637e1cb2a}{BSDEEigen, commit \texttt{fb83a17}.}} Fokker--Planck and linear and nonlinear Schr\"odinger operators each contribute a five- and a ten-dimensional problem, and for the double-well potential we examine the first two modes in one and ten dimensions; these pairs show how a formula changes with dimension or with the requested mode. The remaining 24 problems, which we call non-periodic, come from committor, jump, elliptic, transport, and perforated-domain studies \citep{song2025finite,hardwick2025solving,liang2025finite,hardwick2026multiscale,huynh2026finite}; some of them differ only in dimension while sharing the same solution form. Appendix Table~\ref{tab:fex-all} gives the individual non-periodic instances and their candidate representations.

We count each problem specification once. Instances of a family in different dimensions (for example, Poisson in 20, 50, and 60 dimensions) and different requested modes of one operator (the double-well ground and excited states) are therefore separate instances. Of the 34 instances, 22 have $d\ge10$, four have $d\in\{5,6\}$, and eight are low-dimensional controls with $d\le3$ that isolate a single structural pattern. The last column of Table~\ref{tab:benchmark-count} notes where our specification departs from the original source, for example a corrected sign or a parameter that the source leaves unspecified. The released archive documents each adaptation for the non-periodic problems (see \hyperref[sec:data]{Code and Data Availability}).

\begin{table}[!htb]
\caption{Benchmark instances grouped by the scientific question. Dimensions $d$ count spatial variables; a repeated $d$ denotes a separate instance. Local adaptations are summarized from the archive inventory.}\label{tab:benchmark-count}
\small
\setlength{\tabcolsep}{4pt}
\renewcommand{\arraystretch}{1.15}
\begin{tabular}{@{}>{\raggedright\arraybackslash}p{.2\linewidth}>{\raggedright\arraybackslash}p{.25\linewidth}c>{\raggedright\arraybackslash}p{.15\linewidth}>{\raggedright\arraybackslash}p{.28\linewidth}@{}}
\toprule
Question & Instances ($d$) & $n$ & Source & Local adaptation\\
\midrule
Periodic spectral states and equilibrium densities & Fokker--Planck (5, 10); linear Schr.\ (5, 10); nonlinear Schr.\ (5, 10); double well, two modes (1, 1, 10, 10) & 10 & \citet{han2020solving} & Coefficients from the authors' code; unit-RMS normalization \eqref{eq:norm}; requested mode stated\\
Full-space and Dirichlet eigenpairs & Harmonic (10); quartic (10); Dirichlet Laplace (10) & 3 & \citet{liang2025finite,hardwick2026multiscale} & Full space with explicit $L^2$ normalization; Laplace on $(0,1)^{10}$ with $-\Delta$\\
Transition probabilities & Committors: hyperplane (10), sublevel set (10), concentric spheres (6), rugged Mueller (10) & 4 & \citet{song2025finite} & Full-space bounded formulation (sublevel); reflecting outer boundary fixed (Mueller)\\
Values under jump dynamics & Multiplicative jumps (1, 1); additive jumps (100, 25); variance-gamma put (1) & 5 & \citet{hardwick2025solving} & $T=1$ and independent Gaussian jumps fixed; 25D source term corrected; put payoff and time convention corrected\\
Elliptic, transport, and nonlinear controls & Poisson (20, 50, 60); transport (29); cubic Schr.\ (24); PB (100, 10); reaction--diffusion (60); semilinear (55); perforated domains (2, 2, 3) & 12 & \citet{liang2025finite,hardwick2026multiscale,huynh2026finite} & Numerical mass variant (cubic Schr.); solid unit ball (linear PB); fixed hole geometry and corrected 3D sign; $\nu=\mu=1$\\
\midrule
Total & 22 with $d\ge10$; 4 with $d\in\{5,6\}$; 8 with $d\le3$ & 34 & & \\
\bottomrule
\end{tabular}
\end{table}

\subsection{Model configuration and candidate selection}\label{sec:selection}
The archived configurations record two model identifiers. Across the 24 non-periodic problems, 16 used \texttt{gpt-5.6-sol} and eight used \texttt{gpt-5.6-terra}; across the ten periodic eigenvalue problems, the counts were six and four, respectively. Each problem used the same model for the proposer and reviewer, with reasoning effort set to \texttt{high} for both roles. The non-periodic cases using \texttt{gpt-5.6-terra} were the 50D Poisson equation, the 29D transport equation, the 10D harmonic oscillator, and all five partial integro-differential equations. The periodic cases using that model were the 10D linear Schr\"odinger problem, the 5D nonlinear Schr\"odinger problem, and both 10D double-well modes.

In our experiments the budget, the total number of cycles per problem, equalled the number of cycles run in parallel: two for each non-periodic problem and three for each periodic problem. All cycles were dispatched at once from the root, so each reported candidate comes from a single, independent proposer--reviewer cycle, and the reported arguments are produced within that cycle. The tree search and branch memory (Section~\ref{sec:agents} and Appendix~\ref{app:search}) therefore did not shape the reported results; testing their contribution requires larger budgets. The search parameters were the defaults of our implementation (Appendix~\ref{app:search}).

Each run produced several candidates, and we report one per problem. For the non-periodic problems we report the second archived report (0002). In 19 of the 24 problems the two reports give the same expression. In two more they give the same solution in different forms. For the concentric-sphere committor, report 0001 writes the solution as a one-dimensional integral and report 0002 gives its closed form in terms of the exponential integral; differentiating the closed form recovers the integrand. For the variance-gamma put, report 0001 writes the price in terms of variance-gamma distribution functions and report 0002 as a Gamma--normal mixture integral; the two agree to within $3\times10^{-13}$ at the 20 points of the price table in report 0001. In the remaining three problems both reports are approximate and use different approximating forms.

For the periodic problems we selected one of the three candidates after checking the equation, periodicity, mode, and agreement with the reference; when several candidates gave equivalent forms, we chose one representative. In seven of the ten cases all three gave the same analytic form. In the other three, the alternatives are finite Fourier approximations of the same Mathieu modes, with function errors between $10^{-8}$ and $10^{-3}$ (Appendix~\ref{app:alternatives}). The selection therefore reports what the archived candidates contain, not a success rate. Estimating the probability of success on a fresh run would require a selection rule fixed before inspecting the reference and repeated runs under that rule.

\subsection{Independent evaluation and accuracy metrics}\label{sec:eval}
After the search, we evaluate each selected candidate starting from the saved expression, its parameters, and its normalization. We substitute the candidate into the equation, check the prescribed boundary or initial data, check normalization and mode for eigenfunctions (Section~\ref{sec:clues}), and compare with the reference where one is available. The checks are of three kinds. For the four core problems, Poisson in 20 and 50 dimensions, transport in 29, and cubic Schr\"odinger in 24, we differentiate the saved expressions symbolically (Appendix~\ref{app:checks}). For the ten periodic eigenvalue problems, we compute errors against analytic or converged Fourier references with a separate evaluator (Appendix~\ref{app:provenance}). For the remaining problems, we report the diagnostics recorded in the archived candidate report or its review and identify them as such (Appendix Table~\ref{tab:fex-all}).

For the eigenfunction comparison in Appendix Table~\ref{tab:eigen-published}, the reported error for a candidate is the direct RMS difference
\begin{equation}
 E_{\mathrm{direct}}=\min_{\sigma\in\{-1,1\}}\left(N^{-1}\sum_j
 |\sigma u(x_j)-u_*(x_j)|^2\right)^{1/2},
 \label{eq:direct}
\end{equation}
over $N=100{,}000$ fresh uniform points $x_j$, where $u$ is the saved candidate and $u_*$ is the benchmark reference, each with its prescribed normalization. The sample mean estimates the integral with respect to the uniform probability measure. For eigenvalues we report $E_\lambda=|\lambda-\lambda_*|$, including when $\lambda_*=0$, and where a PDE residual is available we report its RMS separately from the solution error (Appendix Table~\ref{tab:approx-errors}). These quantities evaluate a saved expression, whereas the neural estimates of \citet{han2020solving} use training-dependent normalization and average errors over the final training window.

\subsection{Recorded runtimes}
Appendix Table~\ref{tab:autosr-time} reports the elapsed time for each archived run. The median was 4.98 minutes across the 24 non-periodic problems and 5.51 minutes across the ten periodic eigenvalue problems. Each interval runs from the start of the first agent to the last logged event and excludes queueing and our independent evaluation (Appendix~\ref{app:runtime}).

\section{Structural Arguments and Their Predictions}\label{sec:results}
Each row of Table~\ref{tab:structure} summarizes a structural argument made by the system during the run and gives a testable consequence; the report identifier locates the original derivation. The principal arguments fall into the five patterns of Table~\ref{tab:reasoning}: coordinate separation and spectral ordering (8), substitution and cancellation (7), compensation and moment reduction (4), symmetry reduction and conditional integration (5), and extensions from prescribed data and transport (10). By outcome, the 24 non-periodic candidates (Appendix Table~\ref{tab:fex-all}) comprise 18 explicit formulas, three integral representations, and three approximations, and the ten periodic candidates are all analytic forms in elementary or Mathieu functions. In total, 31 of the 34 candidates are exact and three are approximate.

Throughout this section we distinguish three sources. The argument itself comes from the candidate's \emph{Motivation and explanation}, written before its review. Every report cited in Table~\ref{tab:structure} also contains a review block in which a reviewer, in the same run, rechecked the argument. Recomputations by the authors after the search are stated as such and are marked in the table. We begin with the spectral problems, where the requested mode must be identified in addition to solving the equation.

\subsection{Separability and spectral ordering}\label{sec:doublewell}
For the periodic Schr\"odinger problems on $[0,2\pi]^d$, the archived reports use separation to answer two questions: which one-dimensional factors form the ground state, and which factor changes at the first excitation?

\paragraph{Coordinate products.}
For $\mathcal L=-\Delta+\sum_i a_i\cos x_i$, the selected 5D and 10D reports use the additive potential to separate the operator into one-dimensional periodic problems. Define
\begin{equation}
 F_a(t)=\frac{\operatorname{ce}_0(t/2,2a)}
 {\rms(\operatorname{ce}_0(\cdot/2,2a))}.
\end{equation}
Here $\operatorname{ce}_0(z,q)$ is the even Mathieu function and $a_0(q)$ its characteristic value \citep{wolf2009mathieu}. The selected representation is
\begin{equation}
 u(x)=\prod_i F_{a_i}(x_i),\qquad
 \lambda=\frac14\sum_i a_0(2a_i).
\end{equation}
The factor $1/4$ follows from the coordinate change $z=x_i/2$. These expressions represent the same eigenfunctions as the converged Fourier references used for evaluation. The expressions are exact, but evaluating them requires numerical Mathieu functions, for which we use SciPy \citep{virtanen2020scipy}.

\paragraph{Selecting the excited coordinate.}
For $V=\sum_i A_i\cos(2x_i)$, define RMS-normalized functions
\begin{equation}
 C_A(t)=\frac{\operatorname{ce}_0(t,A/2)}{\rms(\operatorname{ce}_0(\cdot,A/2))},\qquad
 S_A(t)=\frac{\operatorname{se}_1(t,A/2)}{\rms(\operatorname{se}_1(\cdot,A/2))}.
\end{equation}
For this benchmark, \citet{han2020solving} report the gap between the ground and first excited eigenvalues as approximately $0.452$. All three archived reports for the ten-dimensional first excited state (candidates 0001, 0002, and 0003) decompose the Hamiltonian into one-dimensional Mathieu operators and use the resulting additive energies to decide which coordinate is excited. In its \emph{Motivation and explanation}, for example, candidate 0002 writes, ``Since all product excitation costs add, the former is the unique lowest excitation,'' where ``the former'' denotes excitation of coordinate 1.

For the ten-dimensional coefficients $(1.5,0.2,\ldots,0.2)$, the ground state is $\prod_i C_{A_i}(x_i)$ and the selected first excited state is $S_{1.5}(x_1)\prod_{i=2}^{10}C_{0.2}(x_i)$. Their eigenvalues are the corresponding sums of $a_0(A_i/2)$, with the first summand replaced by $b_1(1.5/2)$ for the excited state. The one-dimensional gap $b_1(A/2)-a_0(A/2)$, the cost of exciting one coordinate measured from the ground state, is approximately $0.4519$ for $A=1.5$ and $0.9038$ for $A=0.2$. Exciting coordinate 1 therefore costs about half as much as exciting any other coordinate, so the first excited state changes only the first factor.

The one-dimensional double well with $A=5$ shows why mode ordering needs a check of its own. Its two lowest states are nearly degenerate, with $b_1(5/2)-a_0(5/2)\approx0.077$, and \citet{han2020solving} initialize near the target eigenfunction to reach the excited state. Report 0002 for the excited state instead separates the states by symmetry: it compares the lowest energies in three symmetry sectors and identifies the odd antiperiodic branch as the second-lowest state. The selected states are $C_5$ and $S_5$.

Separation can be exact even when part of the representation is approximate. In the ten-dimensional quartic oscillator, the report separates ten identical one-dimensional operators and predicts a total ground energy of $10E_1$. The candidate itself computes $E_1$ by a harmonic-oscillator-basis diagonalization and fits a three-parameter one-dimensional factor to the resulting numerical eigenfunction; this self-generated solution is the only reference data it uses. Its fitted factor is approximate even though the operator separates exactly. Appendix~\ref{app:checks} gives the defect recorded in the report.

\subsection{Cancellation by substitution}
In this group, substituting a family of functions into the equation makes its terms cancel, and matching coefficients fixes the free parameters. For the 24-dimensional cubic Schr\"odinger problem, candidate 0002 inserts $u=\kappa\exp(b\sum_i\cos x_i)$ into the equation. Matching the coefficients of the distinct terms gives $b=1/24$ and $\kappa^2=1/9$. The constraint prescribes a positive value of the signed integral $\int_{[-1,1]^{24}}u(x)\,dx$, which selects $\kappa=1/3$. This gives two distinct predictions: the PDE residual vanishes pointwise, and changing the sign preserves the equation while violating the mass constraint. Appendix~\ref{app:checks} gives the symbolic check and specifies which mass was supplied.

\paragraph{Nonlinear eigenfunctions.}
The periodic nonlinear benchmark of \citet{han2020solving} takes the form $-\Delta u+u^3+Vu=\lambda u$ with
\begin{equation}
 V(x)=-c^{-2}\exp\left(\frac{2}{d}\sum_i\cos x_i\right)
 +\sum_i\left(\frac{\sin^2 x_i}{d^2}-\frac{\cos x_i}{d}\right)-3.
\end{equation}
The selected expression is $u=c^{-1}\exp(d^{-1}\sum_i\cos x_i)$ and $\lambda=-3$. The 5D report (0003) tests the family $\kappa\exp(\alpha\sum_i\cos x_i)$ and determines $\alpha=1/5$ and $\kappa^2=1/c^2$ by matching the terms that vary with $x$; the kinetic term, the cubic term, and the spatially varying part of the potential then cancel pointwise. Unlike the cubic case, no constraint fixes the sign: reversing it leaves the eigenvalue and the unit-RMS normalization unchanged, so we follow the positive convention of \citet{han2020solving}. Appendix~\ref{app:checks} quantifies the effect of storing the normalization constant $c$ to finite precision.

\paragraph{Zero flux.}
For the Fokker--Planck problems, the operator and potential are
\begin{equation}
 \mathcal Lu=-\Delta u-\nabla\cdot(u\nabla V),\qquad
 V(x)=\sin\left(\sum_{i=1}^d \gamma_i\cos x_i\right).
\end{equation}
The selected expression is $u=e^{-V}/\rms(e^{-V})$, with $\lambda=0$, where $\rms$ denotes the continuous uniform RMS on the periodic domain. The 10D report (0003) obtains this form by setting the probability flux $\nabla u+u\nabla V$ to zero, and then uses a similarity transformation to show that zero is the lowest eigenvalue. The zero function also satisfies $\mathcal Lu=0$; the normalization excludes it and fixes the scale.

\subsection{Compensation and moment reduction}\label{sec:moment}
For jump equations, the useful structure is an ansatz for which the compensated jump term reduces to a few moments of the jump distribution. We use adapted versions of the PIDE examples in \citet{hardwick2025solving} (Table~\ref{tab:benchmark-count}). For both one-dimensional multiplicative-jump tests, $u(t,x)=x$ makes the compensated jump integrand vanish pointwise. The 100- and 25-dimensional additive-jump candidates are $u=\|x\|^2/d$, for which
\begin{equation}
 u(x+Z)-u(x)-Z\cdot\nabla u(x)=\|Z\|^2/d.
\end{equation}

Candidate 0002 for the 100-dimensional problem derives the cancellation for each jump vector before taking the expectation (``For every jump vector $Z$, compensation cancels the terms linear in $Z$''), which reduces the jump contribution to a second moment. The same report continues: each coordinate of $Z$ has mean $m$ and variance $s^2$, so $\mathbb{E}\|Z\|^2/d=m^2+s^2$; at jump intensity $\lambda_J$ the jump contribution is $\lambda_J(m^2+s^2)$; diffusion contributes $\theta^2$, and their sum equals the prescribed source. The terminal quadratic therefore satisfies the full evolution equation with $u_t=0$. The prescribed source is manufactured from this solution and already displays $m^2+s^2$; the structural step is to show that the quadratic persists under the evolution and that the compensated jump term contributes exactly this moment. FEX-PG builds a second-order Taylor expansion of the expectation into its evaluation of every candidate \citep{hardwick2025solving}, and this expansion is exact when the candidate is quadratic; candidate 0002 instead derives the exactness for the given equation. The 25-dimensional instance uses the same quadratic candidate; its diffusion matrix $\Sigma$ has trace $(2d-1)\theta^2$, so the diffusion term is $\tfrac12\operatorname{tr}(\Sigma D^2u)=(2d-1)\theta^2/d$.

\subsection{Symmetry reduction and conditional integration}\label{sec:symmetry}
In this group, a symmetry of the domain, operator, and data reduces the committor to one or two coordinates. The committor benchmarks follow \citet{song2025finite}. For the hyperplane double well, the report reduces the problem to the coordinate $x_1$ and applies an integrating factor, giving
\begin{equation}
 q(x)=\frac{\int_{-1}^{x_1}e^{(s^2-1)^2/T}\,ds}
 {\int_{-1}^{1}e^{(s^2-1)^2/T}\,ds},\qquad T=0.2.
\end{equation}
For the six-dimensional concentric-sphere example, candidate 0002 observes that the domain, operator, potential, and boundary data are invariant under rotations. It sets $q(x)=Q(r)$ and integrates the resulting radial equation to obtain
\begin{equation}
 q(x)=\frac{\int_{\|x\|}^{1} e^{5s^2}s^{-5}\,ds}
 {\int_{1/4}^{1}e^{5s^2}s^{-5}\,ds}.
\end{equation}
Differentiating these one-dimensional integrals verifies the reduced differential equations and the boundary values: in the hyperplane case $q=0$ at $x_1=-1$ and $q=1$ at $x_1=1$, and in the concentric case $q=0$ on the outer sphere $\|x\|=1$ and $q=1$ on the inner sphere $\|x\|=1/4$. Both integrals can be evaluated by quadrature, and the concentric-sphere integral also has a closed form in terms of the exponential integral.

For the sublevel-set committor, rotations in the last nine coordinates leave an axial coordinate and a transverse radius. Writing $z=x_1$ and $r=(\sum_{i=2}^{10}x_i^2)^{1/2}$ gives $\Delta Q=Q_{zz}+Q_{rr}+8Q_r/r$ for $r>0$, so the dimension of the original problem still enters the reduced operator. Candidate 0002 fits a parametrized profile $Q(z,r)$ to the reduced equation. For the rugged Mueller committor, the archived report shows that the transverse derivatives drop out, so the ten-dimensional equation reduces exactly to an equation in $(x_1,x_2)$; it fits the remaining two-coordinate profile to this reduced equation and compares the result with a finite-volume solution that it generates itself. Both examples retain approximation error after the reduction (Appendix Table~\ref{tab:fex-all}).

\paragraph{Conditioning on a random clock.}
The variance-gamma put is reduced in a different way, by conditioning on a random time. Its candidate is a one-dimensional Gamma--normal mixture representation requiring numerical quadrature, not an elementary closed form. For the specified put payoff and time-to-maturity convention, conditioning the discounted payoff on the Gamma time change of \citet{madan1998vg} gives the candidate integral.

\subsection{Extensions from prescribed data and transport}
In this group, the prescribed boundary or initial data already give the formula of the solution on part of the domain, and the argument checks that the formula extends to the whole domain. For the Poisson cases in 20 and 50 dimensions, the boundary trace already gives $\|x\|^2/2$ on the boundary. The structural question is whether the same quadratic extends into the interior: its coordinate curvatures add to $d$, giving the prescribed constant forcing exactly. In the 29-dimensional transport example, the initial data fix the spatial phase. Translating that phase by $t$ preserves the initial profile and satisfies the equation, as the derivative identity in Appendix~\ref{app:checks} shows. The remaining cases in this group follow the same pattern (Table~\ref{tab:structure}): the prescribed data are restrictions of a globally defined formula, and the argument verifies that the formula extends into the interior. As Section~\ref{sec:discussion} notes, this is a weaker test than selecting a mode or reducing a jump term.

\begingroup
\small
\setlength{\tabcolsep}{3pt}
\renewcommand{\arraystretch}{1.12}
\begin{longtable}{@{}>{\raggedright\arraybackslash}p{.225\linewidth}>{\raggedright\arraybackslash}p{.188\linewidth}>{\raggedright\arraybackslash}p{.268\linewidth}>{\raggedright\arraybackslash}p{.265\linewidth}@{}}
\caption{Structural claims in the archived candidate reports. Each case and four-digit candidate ID identifies its \texttt{ansatz.md} in the public archive. The third column paraphrases the candidate's \emph{Motivation and explanation}, written before its review; every cited report also contains an in-run review block. The last column states a consequence that can be checked. A dagger ($\dagger$) marks cases whose consequence the authors recomputed after the search (symbolic differentiation for the four core problems, a separate evaluator for the periodic problems). PB denotes Poisson--Boltzmann.}\label{tab:structure}\\
\toprule
Problem and ID & Structure & Argument in the report & Testable consequence\\
\midrule
\endfirsthead
\multicolumn{4}{@{}l}{Table~\thetable\ (continued)}\\
\toprule
Problem and ID & Structure & Argument in the report & Testable consequence\\
\midrule
\endhead
\midrule\endfoot
\bottomrule\endlastfoot
\addlinespace[3pt]\multicolumn{4}{@{}l}{\itshape Coordinate separation and spectral ordering (8 cases)}\\*
Quartic oscillator, 10D (\texttt{0002}) & Product ground state & Split $H$ into ten identical 1D operators. & Energy $10E_1$; fitted 1D factor is approximate.\\
Dirichlet Laplace, 10D (\texttt{0002}) & Tensor sine basis & Minimize the sum of 1D Dirichlet energies. & All mode indices equal one; $\lambda=10\pi^2$.\\
Linear Schr., 5D (\texttt{0003})$^\dagger$ & Mathieu product & Separate the coordinates; set $z=x_i/2$. & Energies add with scale factor $1/4$.\\
Linear Schr., 10D (\texttt{0006})$^\dagger$ & Mathieu product & Combine ten 1D periodic ground states. & The normalized product has additive energy.\\
Double well, 1D ground (\texttt{0002})$^\dagger$ & Even Mathieu mode & Reduce to the even periodic ground-state equation. & $\lambda=a_0(5/2)$.\\
Double well, 1D excited (\texttt{0002})$^\dagger$ & Parity and mode ordering & Compare the lowest energies in three symmetry sectors. & The odd antiperiodic branch is the second-lowest state.\\
Double well, 10D ground (\texttt{0003})$^\dagger$ & Product ground state & Add the minima of commuting 1D operators. & All ten factors are ground modes.\\
Double well, 10D excited (\texttt{0001}--\texttt{0003}; quoted: \texttt{0002})$^\dagger$ & Gap ordering & All three reports compare strong- and weak-coordinate excitation costs. & Only coordinate 1 changes mode.\\
\addlinespace[3pt]\multicolumn{4}{@{}l}{\itshape Substitution and cancellation (7 cases)}\\*
Cubic Schr., 24D (\texttt{0002})$^\dagger$ & Exponential substitution & Match $\kappa e^{b\sum\cos x_i}$ term by term. & $b=1/24$; positive mass selects $\kappa=1/3$.\\
Harmonic oscillator, 10D (\texttt{0002}) & Gaussian substitution & Cancel the coefficient of $\|x\|^2$ in $Hu/u$. & Gaussian width $a=1$; energy 10.\\
Nonlinear PB, 10D (\texttt{0002}) & Radial substitution & Match the argument of $\sinh$ in the forcing. & $u=2r^2$ gives $\Delta u=40$.\\
Fokker--Planck, 5D (\texttt{0003})$^\dagger$ & Zero flux & Insert $e^{-V}$ into the flux. & Flux vanishes pointwise; $\lambda=0$.\\
Fokker--Planck, 10D (\texttt{0003})$^\dagger$ & Zero flux & Transform the operator to nonnegative form. & The zero eigenvalue is the lowest.\\
Nonlinear Schr., 5D (\texttt{0003})$^\dagger$ & Exponential substitution & Match kinetic and potential terms in $\kappa e^{\alpha\sum\cos x_i}$. & $\alpha=1/5$ and $\lambda=-3$.\\
Nonlinear Schr., 10D (\texttt{0003})$^\dagger$ & Exponential substitution & Cancel coordinate-dependent terms. & $\alpha=1/10$ and $\lambda=-3$.\\
\addlinespace[3pt]\multicolumn{4}{@{}l}{\itshape Compensation and moment reduction (4 cases)}\\*
Multiplicative jump I, 1D (\texttt{0002}) & Linear compensation & Insert the linear terminal payoff. & Jump integrand vanishes for every jump.\\
Multiplicative jump II, 1D (\texttt{0002}) & Linear compensation & Retain the drift in the linear ansatz. & Jump term vanishes; drift cancels the source.\\
Additive jump I, 100D (\texttt{0002}) & Second moment & Expand the compensated quadratic increment. & Only $\mathbb E\|Z\|^2/100$ remains in the expectation.\\
Additive jump II, 25D (\texttt{0002}) & Second moment & Expand the jump and contract the quadratic Hessian. & Diffusion depends on $\operatorname{tr}(\Sigma)/25$.\\
\addlinespace[3pt]\multicolumn{4}{@{}l}{\itshape Symmetry reduction and conditional integration (5 cases)}\\*
Hyperplane committor, 10D (\texttt{0002}) & Axial integral & Apply an integrating factor in $x_1$. & $Q'\propto e^{W/T}$.\\
Sublevel committor, 10D (\texttt{0002}) & Axial and radial reduction & Group the last nine coordinates by radius. & The radial Laplacian contributes $8Q_r/r$; fitted profile.\\
Concentric spheres, 6D (\texttt{0002}) & Radial integral & Use rotation invariance and integrate the radial ODE. & $Q'\propto e^{5r^2}r^{-5}$.\\
Rugged Mueller, 10D (\texttt{0002}) & Two active coordinates & Eliminate transverse derivatives in the ansatz. & Reduced profile depends on $x_1,x_2$; fitted approximation.\\
Variance-gamma put, 1D (\texttt{0002}) & Conditional integral & Condition the discounted payoff on the Gamma clock. & One integral over clock time remains.\\
\addlinespace[3pt]\multicolumn{4}{@{}l}{\itshape Extensions from prescribed data and transport (10 cases)}\\*
Poisson, 20D (\texttt{0002})$^\dagger$ & Quadratic trace extension & Each diagonal second derivative is 1. & $-\Delta u=-20$.\\
Poisson, 50D (\texttt{0002})$^\dagger$ & Quadratic trace extension & Match $A+B\|x\|^2$ to forcing and trace. & $B=1/2$, $A=0$.\\
Transport, 29D (\texttt{0002})$^\dagger$ & Characteristic translation & Transport the initial phase along the diagonal. & The phase advances by $t$.\\
Linear PB, 100D (\texttt{0002}) & Single Laplace eigenmode & Apply $\Delta$ to the supplied cosine sum $S$. & $(\Delta-1)S=-5S$.\\
Perforated square I, 2D (\texttt{0002}) & Trace extension & Differentiate the prescribed sine product. & Same trace on the outer and hole boundaries.\\
Perforated square II, 2D (\texttt{0002}) & Trace extension & Restrict the global sine product to exposed arcs. & No correction for overlapping holes.\\
Perforated cube, 3D (\texttt{0002}) & Trace extension & Differentiate the exponential boundary expression. & One expression satisfies all hole traces.\\
Poisson, 60D (\texttt{0002}) & Quadratic trace extension & Sum equal coordinate curvatures. & $-\Delta u=-60$.\\
Reaction--diffusion, 60D (\texttt{0002}) & Polynomial closure & Apply the Laplacian to the cubic trace. & $\Delta\sum x_i^3=6\sum x_i$.\\
Semilinear elliptic, 55D (\texttt{0002}) & Exponential trace extension & Use the chain rule on $e^C$. & $\Delta e^C=(\lVert\nabla C\rVert^2-C)e^C$.\\
\end{longtable}
\endgroup

\section{Discussion and Limitations}\label{sec:discussion}
A structural claim can be correct even when the expression that realizes it is not exact. In the quartic oscillator the operator separates exactly, yet a fitted factor leaves a measurable defect. Conversely, substitution in the double well can succeed for the wrong spectral mode. These cases suggest checking three things separately: whether the proposed reduction is valid, whether the expression that realizes it is accurate, and whether conditions such as the requested mode are met. A Rayleigh quotient can be especially insensitive to a small eigenfunction error because the energy is stationary at a normalized eigenfunction, so the quartic example in Appendix~\ref{app:checks} reports the operator defect alongside the energy.

The checks also differ in who performed them. The archived reports show which tests a candidate actually performed, but the proposer and reviewer used the same model in each run and may share blind spots. Our independent checks cover the four core problems and the ten periodic problems; for the other 20 problems the reported diagnostics come from the candidate report and its review.

The strength of the evidence also differs across the five patterns. In the ten extensions from prescribed data, the boundary or initial data already exhibit the formula of the solution; for the Poisson and perforated-domain problems, the trace is the restriction of a globally defined manufactured solution. The structural step there is to confirm that the formula extends into the interior, a weaker test than selecting a spectral mode or reducing a jump term to a moment. A similar caveat applies to the additive-jump problems, whose source term already displays the relevant moment.

The candidates also differ in exactness. Three of the 34 instances remain approximate: the quartic oscillator, whose one-dimensional factor has no known elementary form, and the sublevel-set and rugged Mueller committors, where the reduction leaves a two-coordinate profile that the candidate fits. In these cases the remaining error lies mainly in the fitted factor or profile rather than in the reduction.

Four limitations bear on how far these results generalize. First, all 34 problems are adapted from published work, so prior model exposure to them remains possible, although the problem statements omit the target solutions; for the periodic problems the candidate was also selected after comparison with the reference (Section~\ref{sec:selection}). A prospective test with perturbed coefficients must fix the selection rule before evaluating the results. Second, access to Mathieu functions puts a full spectral solution within reach of a short expression, so a comparison of search methods needs to specify the functions each may use. Third, the FEX-PG runtimes reported by \citet{hardwick2025solving} and our archived runs have different computational scopes (Appendix~\ref{app:runtime}); a speed comparison requires matched tasks and timing boundaries. Fourth, every reported candidate came from a single proposer--reviewer cycle, so the contribution of review feedback and tree search remains to be tested under larger budgets.

\section{Conclusion}
Our mechanism automates a step that has so far been carried out by hand: the mathematical reasoning that identifies the structure of a high-dimensional PDE before it is solved. LLM agents derive that structure from the equation and its prescribed conditions without human input, so a problem can be reduced before it is solved rather than approximated in its original form. In the problems studied here, separation turned a ten-dimensional eigenvalue problem into a comparison of one-dimensional spectral gaps, symmetry reduced two committor problems to one-dimensional integrals, and a quadratic ansatz reduced a 100-dimensional nonlocal term to a single moment of the jump law.

Two of the recorded arguments establish properties that a residual check alone cannot establish. In the ten-dimensional double well, the product hypothesis led all three reports for the first excited state to compare excitation costs, approximately $0.4519$ for the first coordinate against $0.9038$ for each of the others, and so to identify the coordinate that changes mode, a question that substitution alone cannot settle. In the 24-dimensional cubic Schr\"odinger equation, coefficient matching fixed the amplitude up to sign, and the prescribed signed integral selected $\kappa=1/3$. Each argument predicts something that can be checked independently of the final expression: an excited coordinate and a sign. Where a representation remains approximate, as for the fitted quartic factor or the five-term Fourier expansion of candidate 0003 for the one-dimensional double well, whose report records the size of the first omitted harmonic (Appendix~\ref{app:checks}), the argument still states which part is exact and which part is fitted.

A derived structure also serves other methods. It identifies the reduced problem that a numerical solver should solve: for the quartic oscillator and the rugged Mueller committor, the candidates themselves solved the reduced one- and two-dimensional problems numerically (Sections~\ref{sec:doublewell} and~\ref{sec:symmetry}), a far smaller task than the original ten-dimensional one. In the same way, a derived structure can supply an ansatz or an operator set to symbolic regression, and a reduced equation or an identified mode to a numerical solver designed by LLM agents. Structural reasoning and numerical or symbolic solvers are therefore complementary: the reasoning determines the reduced problem, and a solver then computes its solution. Open questions are whether the same structures emerge when the coefficients are perturbed and the selection rule is fixed in advance, and how much review feedback and tree search add when the budget allows lines of reasoning to build on one another.

\section*{Code and Data Availability}\label{sec:data}
The problem statements, candidate expressions, verification scripts, and numerical results are available at \url{https://github.com/Daviddjddu/autosr-pde-benchmarks}. The \path{periodic/candidates} directory contains all three saved candidates for each periodic eigenvalue problem. The \path{nonperiodic/cases} directory contains the reports for the 24 non-periodic problems.

\section*{Acknowledgments}
We used OpenAI Codex to help draft, revise, and typeset the manuscript.
We thank OpenAI for providing model access through the ChatGPT for Academic Researchers program.
We also thank Anthropic for Claude, which we used to generate code, assist with the experiments, and polish the language of the manuscript.

\appendix
\section{Data Provenance and Reproducibility}\label{app:provenance}
\paragraph{Problem inputs and attribution.}
For the ten periodic eigenvalue problems, the archived model-start records identify the problem statement and the user notes for both proposer and reviewer. Each statement specifies the equation and its constraints. None gives the target eigenfunction, eigenvalue, or paper citation, and both user-note fields are empty in all ten projects. No human input was provided during any of the 34 runs; the periodic records document this directly, and for the non-periodic runs it follows from our run protocol. For attribution we use the preserved candidate report, its review block, and any accompanying calculations. Across the 34 problems, 77 of the 78 archived candidate reports contain a motivation section, and 76 contain a review block. We attribute an argument to the candidate only when its report states the reasoning before the review. Dispatch logs identify agent starts but do not preserve complete conversations or tool-access histories. The evidence establishes what was recorded during a run; prior exposure to a published problem remains possible.

\paragraph{Periodic eigenfunction comparisons.}
Table~\ref{tab:eigen-published} draws on the archived values in \path{periodic/results/comparison/comparison.csv}. The archived direct-RMS evaluation uses seed 20261026 and 100,000 points per case. Table entries are rounded to three significant digits. For the linear and double-well cases the evaluator compares Mathieu functions with a Fourier reference truncated at harmonic 32, checking convergence against harmonic 20. Errors near floating-point precision can vary across evaluations. For example, a rerun of the 1D double-well excited state gave a direct RMS difference of $1.88\times10^{-14}$, compared with the archived $1.24\times10^{-14}$.

\begin{table}[!htb]
\centering
\caption{Published errors from \citet{han2020solving} and errors for the selected candidate expressions. Published function estimates include training-period statistics, while our evaluation uses direct RMS error on fresh points. NR indicates an unreported value.}
\label{tab:eigen-published}
\resizebox{\textwidth}{!}{\begin{tabular}{lrrrr}
\toprule
& \multicolumn{2}{c}{Function error (different estimators)} & \multicolumn{2}{c}{Eigenvalue absolute error} \\
\cmidrule(lr){2-3}\cmidrule(lr){4-5}
Case & Published $L^2$ & Candidate RMS & Published & Candidate \\
\midrule
FP 5D & $2.91\!\times\!10^{-2}$ & $1.74\!\times\!10^{-16}$ & $3.08\!\times\!10^{-3}$ & $0$ \\
FP 10D & $1.62\!\times\!10^{-2}$ & $4.34\!\times\!10^{-16}$ & $3.58\!\times\!10^{-3}$ & $0$ \\
Linear 5D & $7.87\!\times\!10^{-3}$ & $4.20\!\times\!10^{-15}$ & $8.84\!\times\!10^{-4}$ & $4.86\!\times\!10^{-17}$ \\
Linear 10D & $1.19\!\times\!10^{-2}$ & $7.30\!\times\!10^{-15}$ & $1.40\!\times\!10^{-3}$ & $8.33\!\times\!10^{-17}$ \\
Nonlinear 5D & $8.07\!\times\!10^{-3}$ & $0$ & $1.53\!\times\!10^{-3}$ & $0$ \\
Nonlinear 10D & $4.60\!\times\!10^{-3}$ & $0$ & $2.60\!\times\!10^{-4}$ & $0$ \\
Double well 10D, ground & $3.95\!\times\!10^{-3}$ & $2.43\!\times\!10^{-15}$ & $2.34\!\times\!10^{-3}$ & $2.78\!\times\!10^{-16}$ \\
Double well 10D, excited & $5.65\!\times\!10^{-3}$ & $3.02\!\times\!10^{-14}$ & $2.23\!\times\!10^{-3}$ & $1.55\!\times\!10^{-15}$ \\
Double well 1D, ground & $\text{NR}$ & $2.25\!\times\!10^{-15}$ & $\text{NR}$ & $2.22\!\times\!10^{-15}$ \\
Double well 1D, excited & $\text{NR}$ & $1.24\!\times\!10^{-14}$ & $\text{NR}$ & $4.88\!\times\!10^{-15}$ \\
\bottomrule
\end{tabular}
}
\end{table}

\paragraph{Archive of the non-periodic problems.}
Of 41 archived projects (107 reports, including duplicates and non-PDE material), 27 map to the 24 non-periodic cases in Table~\ref{tab:fex-all} (\path{nonperiodic/inventory.csv}). We use report 0002 throughout (Section~\ref{sec:selection}), taking the numerical-mass variant for cubic Schr\"odinger. Diagnostics for cases outside the four core problems come from the archived reports and reviews.

The script \path{nonperiodic/verify_core_expressions.py} checks the four core PDE identities, and the file \path{nonperiodic/results/core_identity_checks.json} records the results. The mass quadrature is archived separately. When checking our specifications against the original sources, we used the FEX code at revision \texttt{2206549} and the committor-FEX code at revision \texttt{80906e6}.

The archived sublevel-set committor report (0002) gives residual RMS $0.0588753$ on a separate evaluation set of 2,833 points. Its reviewer identifies an oblique far-field path along which the residual grows.

\begingroup
\small
\setlength{\tabcolsep}{4pt}
\renewcommand{\arraystretch}{1.06}
\begin{longtable}{@{}lrll@{}}
\caption{Candidate solutions and their differences from the analytic or numerical references for the 24 non-periodic problem specifications. The dimension $d$ counts spatial variables, $r=\|x\|$, and $C=d^{-1}\sum_i\cos x_i$.}
\label{tab:fex-all}\\
\toprule
Problem & $d$ & Candidate $\widehat u$ & $\widehat u-u_{\rm ref}$\\
\midrule
\endfirsthead
\multicolumn{4}{@{}l}{\small Table~\thetable\ (continued)}\\
\toprule
Problem & $d$ & Candidate $\widehat u$ & $\widehat u-u_{\rm ref}$\\
\midrule
\endhead
\midrule
\endfoot
\bottomrule
\endlastfoot
\multicolumn{4}{@{}l}{\textit{Elliptic and transport benchmarks}}\\*
Poisson & 20 & $r^2/2$ & $0$\\*
Poisson & 50 & $r^2/2$ & $0$\\*
Linear transport & 29 & $\sin(t+\frac{\pi}{4}\sum_i x_i)$ & $0$\\*
Cubic Schr\"odinger & 24 & $e^{C}/3$ & $0$\\*
Harmonic oscillator & 10 & $\pi^{-5/2} e^{-r^2/2}$, $\lambda=10$ & $0$\\*
Quartic oscillator & 10 & $\prod_i\widehat\phi(x_i)$ & $\prod_i\widehat\phi(x_i)-\prod_i\phi_{\rm sp}(x_i)$\\
\addlinespace[5pt]
\multicolumn{4}{@{}l}{\textit{Multiscale and geometric benchmarks}}\\*
Linear Poisson--Boltzmann & 100 & $\sum_i\cos(2x_i)$ & $0$\\*
Nonlinear Poisson--Boltzmann & 10 & $2r^2$ & $0$\\*
Perforated square, domain 1 & 2 & $\sin(7\pi x_1)\sin(7\pi x_2)$ & $0$\\*
Perforated square, domain 2 & 2 & $\sin(7\pi x_1)\sin(7\pi x_2)$ & $0$\\*
Perforated cube & 3 & $\exp(\sum_i\sin(7\pi x_i))$ & $0$\\*
Dirichlet Laplace eigenpair & 10 & $32\prod_i\sin(\pi x_i)$, $\lambda=10\pi^2$ & $0$\\
\addlinespace[5pt]
\multicolumn{4}{@{}l}{\textit{Committor benchmarks}}\\*
Hyperplane committor & 10 & One-dimensional integral in $x_1$ & $0$\\*
Sublevel-set committor & 10 & Fitted axial and radial profile & No reference in archive\\*
Concentric-sphere committor & 6 & Radial integral in $r$ & $0$\\*
Rugged Mueller committor & 10 & $p_Ae^{P_4}/(p_Ae^{P_4}+p_B)$ & $\dfrac{p_Ae^{P_4}}{p_Ae^{P_4}+p_B}-q_{\rm FV}$\\
\addlinespace[5pt]
\multicolumn{4}{@{}l}{\textit{Additional elliptic benchmarks}}\\*
Poisson & 60 & $r^2/2$ & $0$\\*
Reaction--diffusion & 60 & $\sum_i x_i^3$ & $0$\\*
Semilinear elliptic & 55 & $e^{C}$ & $0$\\
\addlinespace[5pt]
\multicolumn{4}{@{}l}{\textit{Partial integro-differential equations}}\\*
Multiplicative jumps, case 1 & 1 & $x$ (zero drift coefficient) & $0$\\*
Multiplicative jumps, case 2 & 1 & $x$ (nonzero drift coefficient) & $0$\\*
Additive jumps, case 1 & 100 & $r^2/d$ & $0$\\*
Additive jumps, case 2 & 25 & $r^2/d$ & $0$\\*
Variance-gamma put & 1 & Gamma--normal mixture integral & $0$ (discounted payoff)\\
\end{longtable}
\par\smallskip
\noindent\begin{minipage}{\linewidth}\footnotesize
Zero denotes an identity for the local problem specification before numerical evaluation. For the put, the reference is the expected discounted payoff under the specified jump law. For transport, the comparison uses the traveling-wave solution. The four core PDE identities were independently differentiated; the cubic Schr\"odinger mass was checked by quadrature. For the quartic oscillator, $\widehat\phi$ and $\phi_{\rm sp}$ denote the normalized variational factor and its 120-basis spectral reference with the same sign at the origin. For rugged Mueller, $p_A,p_B$ enforce the target boundaries, $P_4$ is the fitted quartic, and $q_{\rm FV}$ is the finite-volume reference on its grid.
\end{minipage}
\endgroup

\section{Candidate Eigenfunctions for the Ten Periodic Problems}\label{app:alternatives}
Table~\ref{tab:alternatives} lists the two alternatives to each expression in Table~\ref{tab:eigen}. Candidate numbers are local to each problem. In the table, $h(x)=\exp(d^{-1}\sum_i\cos x_i)$, $C_*=1/\rms(e^{-V})$, and $P(x)=\prod_{i=2}^{10}C_{0.2}(x_i)$. The ten-dimensional linear Schr\"odinger project has three saved expressions numbered 0004--0006. In the nonlinear cases, the comparison uses the rounded constant in the supplied potential; the normalization discrepancy quantified in Appendix~\ref{app:checks} applies to all three candidates.

\begin{table}[!htb]
\centering\small
\caption{Selected candidate ID and both alternatives. A dagger marks a finite approximation evaluated in Table~\ref{tab:approx-errors}. The one-dimensional reports marked with a dagger also describe the exact Mathieu form.}
\label{tab:alternatives}
\begin{tabular}{@{}llcll@{}}
\toprule
Problem & Case & Selected & First alternative & Second alternative\\
\midrule
Fokker--Planck & 5D & 0003 & 0001, $C_* e^{-V}$ & 0002, $C_*e^{-V}$\\
 & 10D & 0003 & 0001, $C_*e^{-V}$ & 0002, $C_*e^{-V}$\\
Linear Schr. & 5D & 0003 & 0001, $\prod_i F_{a_i}(x_i)$ & 0002, $\prod_i F_{a_i}(x_i)$\\
 & 10D & 0006 & 0004, $\prod_i F_{a_i}(x_i)$ & 0005, $\prod_i F_{a_i}(x_i)$\\
Nonlinear Schr. & 5D & 0003 & 0001, $h/c$ & 0002, $h/c$\\
 & 10D & 0003 & 0001, $h/c$ & 0002, $h/c$\\
Double well & 10D, ground & 0003 & 0001, $G_{10}^{\dagger}$ & 0002, $C_{1.5}(x_1)P(x)$\\
 & 10D, excited & 0003 & 0001, $S_{1.5}(x_1)P(x)$ & 0002, $S_{1.5}(x_1)P(x)$\\
 & 1D, ground & 0002 & 0001, $U_6^{\dagger}$ & 0003, $U_5^{\dagger}$\\
 & 1D, excited & 0002 & 0001, $W_5^{\dagger}$ & 0003, $W_5^{\dagger}$\\
\bottomrule
\end{tabular}
\end{table}

\paragraph{Ten-dimensional double well.}
Candidate 0001 for the ground state uses a normalized product,
\[
 G_{10}(x)=\frac{g(x)}{\rms(g)},\qquad
 g(x)=\prod_{i=1}^{10}\exp\!\bigl[-b_i\cos(2x_i)-c_i\cos(4x_i)\bigr].
\]
The first factor has $(b_1,c_1)=(0.3628651586,\,0.01544732611)$.
The other nine share $(b_i,c_i)=(0.04996879050,\,0.0003117133361)$.

\paragraph{One-dimensional double well.}
The ground-state candidates use even cosine harmonics, and the first excited-state candidates use odd sine harmonics:
\[
 U_K(x)=\sum_{n=0}^{K-1}a_n\cos(2nx),\qquad
 W_5(x)=\sum_{n=0}^{4}b_n\sin\bigl((2n+1)x\bigr).
\]
The coefficients below are rounded for display. The two excited-state candidates agree to the precision shown. A dash marks a harmonic omitted from the expansion.
\begin{center}
\begin{tabular}{@{}crrr@{}}
\toprule
& \multicolumn{2}{c}{Ground state: $a_n$} & \multicolumn{1}{c}{First excited state: $b_n$}\\
\cmidrule(lr){2-3}\cmidrule(l){4-4}
$n$ & $U_6$ (0001) & $U_5$ (0003) & $W_5$ (0001, 0003)\\
\midrule
0 & $0.851858$ & $0.851858$ & $1.37777$\\
1 & $-0.733646$ & $-0.733646$ & $-0.317621$\\
2 & $0.101958$ & $0.101958$ & $0.0294597$\\
3 & $-0.00669748$ & $-0.00669746$ & $-0.00144407$\\
4 & $0.00025334$ & $0.000253105$ & $0.0000434562$\\
5 & $-6.2\times10^{-6}$ & --- & ---\\
\bottomrule
\end{tabular}
\end{center}

\noindent\begin{minipage}{\linewidth}
\centering\small
\captionof{table}{Finite double-well approximations evaluated with the coefficients printed in each candidate report. Function and PDE residual RMS use the same 100,000 uniform test points per case (seed 20261026). The function comparison allows an overall sign change.}
\label{tab:approx-errors}
\begin{tabular}{@{}llrrr@{}}
\toprule
Case & ID & Function RMS error & PDE residual RMS & $|\widehat\lambda-\lambda_*|$\\
\midrule
10D, ground & 0001 & $8.42\times10^{-4}$ & $2.93\times10^{-2}$ & $2.42\times10^{-5}$ \\
1D, ground & 0001 & $7.51\times10^{-8}$ & $1.10\times10^{-5}$ & $8.20\times10^{-13}$ \\
1D, ground & 0003 & $4.39\times10^{-6}$ & $4.48\times10^{-4}$ & $1.96\times10^{-9}$ \\
1D, excited & 0001 & $6.27\times10^{-7}$ & $7.70\times10^{-5}$ & $4.80\times10^{-11}$ \\
1D, excited & 0003 & $6.27\times10^{-7}$ & $7.70\times10^{-5}$ & $4.80\times10^{-11}$ \\
\bottomrule
\end{tabular}
\end{minipage}

\section{Runtime by Benchmark}\label{app:runtime}
For each problem we matched the archived candidate reports to the project export and used the event log for the corresponding run. The interval starts when the first agent for the saved candidates starts and ends at the final logged event. The entry for a problem is a single elapsed time, including periods when candidates ran concurrently. Earlier attempts, queueing before the first agent starts, and our subsequent independent verification are outside this interval. For the 24D cubic Schr\"odinger mass variant the final event is unscored; the listed time measures the recorded work. The 100D additive-jump row uses the base project.

\begin{table}[!htb]
\centering
\caption{Elapsed time for the archived run on each problem. Times are in minutes and seconds, rounded to the nearest second; $d$ counts spatial dimensions.}
\label{tab:autosr-time}
\small
\begin{tabular}{@{}lrr@{\qquad}lrr@{}}
\toprule
Problem & $d$ & min:s & Problem & $d$ & min:s\\
\midrule
\multicolumn{6}{@{}l}{\textit{Non-periodic problems}}\\
Poisson & 20 & 4:41 & Hyperplane committor & 10 & 5:39\\
Poisson & 50 & 5:26 & Sublevel-set committor & 10 & 17:24\\
Linear transport & 29 & 5:03 & Concentric-sphere committor & 6 & 3:59\\
Cubic Schr\"odinger & 24 & 4:24 & Rugged Mueller committor & 10 & 13:41\\
Harmonic oscillator & 10 & 7:29 & Poisson & 60 & 4:08\\
Quartic oscillator & 10 & 10:53 & Reaction--diffusion & 60 & 3:58\\
Linear Poisson--Boltzmann & 100 & 8:06 & Semilinear elliptic & 55 & 4:55\\
Nonlinear Poisson--Boltzmann & 10 & 4:10 & Multiplicative jumps, case 1 & 1 & 5:44\\
Perforated square, domain 1 & 2 & 4:02 & Multiplicative jumps, case 2 & 1 & 4:09\\
Perforated square, domain 2 & 2 & 4:26 & Additive jumps, case 1 & 100 & 4:21\\
Perforated cube & 3 & 6:07 & Additive jumps, case 2 & 25 & 8:35\\
Dirichlet Laplace eigenpair & 10 & 4:41 & Variance-gamma put & 1 & 8:55\\
\addlinespace[5pt]
\multicolumn{6}{@{}l}{\textit{Periodic eigenvalue problems}}\\
Fokker--Planck & 5 & 5:24 & Nonlinear Schr\"odinger & 10 & 7:59\\
Fokker--Planck & 10 & 4:49 & Double well, ground & 1 & 5:38\\
Linear Schr\"odinger & 5 & 6:47 & Double well, excited & 1 & 4:20\\
Linear Schr\"odinger & 10 & 4:47 & Double well, ground & 10 & 4:18\\
Nonlinear Schr\"odinger & 5 & 7:43 & Double well, excited & 10 & 9:40\\
\bottomrule
\end{tabular}
\end{table}

On the 100-dimensional additive-jump problem, the search used \texttt{gpt-5.6-terra} for both the proposer and reviewer and returned the quadratic solution in 4 minutes 21 seconds of logged wall time. This run was shorter than the mean runtime that \citet{hardwick2025solving} report for FEX-PG on the corresponding source example (Table~2 in the preprint, arXiv:2410.00835v2). The problem specifications, hardware, and timing protocols were not matched, so this comparison applies only to the recorded times.

\clearpage
\section{Benchmark Checks and Formula Comparisons}\label{app:checks}
\subsection{Symbolic checks on the four core problems}
Appendix Table~\ref{tab:fex-core} records the core candidate expressions. For Poisson, $-\Delta u=-d$ and the quadratic trace matches the prescribed boundary data. For the transport equation, direct differentiation gives
\begin{equation}
 \frac{\pi d}{4}u_t-\sum_i u_{x_i}=0,
 \qquad u(0,x)=\sin\left(\frac\pi4\sum_i x_i\right).
\end{equation}
The prescribed data already contain part of the answer. The Poisson boundary data give the quadratic formula on the boundary, and the transport initial data give the spatial phase. Extending the quadratic into the interior gives the required constant Laplacian. For transport, the inferred time shift makes the phase derivatives cancel and preserves the prescribed initial profile. Uniqueness on the specified cylinder would require additional inflow conditions. For the cubic Schr\"odinger equation, write $C=d^{-1}\sum_i\cos x_i$ and $Q=d^{-2}\sum_i\sin^2x_i$. With $V=-e^{2C}/9+Q-C$ and $u=e^C/3$, the identities $\Delta C=-C$ and $|\nabla C|^2=Q$ imply
\begin{equation}
 -\Delta u+u^3+Vu
 =u(C-Q)+u\left(e^{2C}/9-e^{2C}/9+Q-C\right)=0.
\end{equation}
Using SymPy \citep{meurer2017sympy}, we independently differentiated each transcribed expression at its stated dimension, including all 24 coordinates in the nonlinear example. Each substitution gives a symbolic residual of zero.

\begin{table}[!htb]
\centering
\caption{Recovered expressions for the four core problems. The final column gives the error scale reported for each problem family by \citet{liang2025finite}.}
\label{tab:fex-core}
\begin{tabular}{llll}
\toprule
Problem & $d$ & Candidate expression & FEX reported scale\\
\midrule
Poisson & 20, 50 & $\tfrac12\sum_i x_i^2$ & $O(10^{-7})$\\
Transport & 29 & $\sin(t+\tfrac\pi4\sum_i x_i)$ & $O(10^{-7})$\\
Cubic Schr\"odinger & 24 & $\tfrac13\exp(\tfrac1{24}\sum_i\cos x_i)$ & $O(10^{-5})$\\
\bottomrule
\end{tabular}

\end{table}

\citet{liang2025finite} report recovery of the Poisson and transport (conservation-law) structures with errors of order $10^{-7}$ in single precision, and nonlinear Schr\"odinger errors of order $10^{-5}$. They relate the latter behavior to Monte Carlo error in the integral constraint. The archived candidates recover the same reference formulas. Comparing an exact symbolic identity with a single-precision fitted evaluation does not isolate an algorithmic accuracy advantage; both methods can identify the appropriate structure.

\paragraph{Mass constraint for the nonlinear Schr\"odinger problem.}
Two archived variants specify the mean through a one-dimensional integral involving $e^{\cos(s)/24}$, which reveals the exponent $1/24$ in the input itself. The main result here instead uses candidate 0002 of \texttt{A03\_schrodinger\_24d\_different}, whose input specifies only the numerical total mass
\begin{equation}
 M=12978330.4885762528832036652802874678041945172225455022002258
\end{equation}
with declared rounding uncertainty below $10^{-52}$. Its archived high-precision quadrature reproduces this value with a difference of $0$ at the declared precision. Its saved residual diagnostic reports RMS $R/u=8.43\times10^{-17}$, a normalized residual rather than relative solution error. The other input versions are retained as historical variants and are not counted as additional benchmark successes.

\paragraph{Poisson--Boltzmann equations and perforated domains.}
The Poisson--Boltzmann candidates are $\sum_{i=1}^{100}\cos(2x_i)$ and $2\|x\|^2$ for the linear and nonlinear problems, respectively. They satisfy $(\Delta-1)u=-5\sum_i\cos(2x_i)$ and $-\Delta u+\sinh u=-40+\sinh(2\|x\|^2)$ with their supplied traces. For the perforated domains studied by \citet{hardwick2026multiscale}, two local two-dimensional examples return $\sin(7\pi x_1)\sin(7\pi x_2)$, and the three-dimensional example returns $\exp(\sum_{i=1}^3\sin(7\pi x_i))$. Because the boundary data are restrictions of these globally defined manufactured solutions, the same expressions satisfy every exposed hole boundary. This checks recovery of the specified solution but does not establish performance on geometries with unrelated boundary data. The local three-dimensional forcing uses the corrected sign documented in the released archive.

\paragraph{Additional elliptic and spectral examples.}
For the elliptic examples adapted from \citet{huynh2026finite}, the candidates are $u=\|x\|^2/2$ for 60D Poisson and $u=\sum_i x_i^3$ for 60D reaction--diffusion. For the 55D semilinear problem, the candidate is $u=\exp(\sum_i\cos x_i/55)$. The latter two instances use the explicitly chosen coefficients $\nu=\mu=1$, rather than verified source settings. The 55D specification also requires a nonnegative solution. The adapted Dirichlet Laplace problem on $(0,1)^{10}$ returns $u=32\prod_i\sin(\pi x_i)$ and $\lambda=10\pi^2$. The full-space harmonic oscillator returns $u=\pi^{-5/2}e^{-\|x\|^2/2}$ and $\lambda=10$. Their domains and sign conventions differ from those in the source papers (Table~\ref{tab:benchmark-count}).

For the quartic oscillator, candidate 0002 uses a product of ten fitted one-dimensional factors. The one-dimensional quartic factor admits high-accuracy spectral calculations in a harmonic oscillator basis \citep{okun2021quartic}. The reported ground energy $10.65285509544$ comes from a spectral diagonalization that the candidate performed itself, separately from its fitted ansatz. In the same report, quadrature of the fitted product gives the Rayleigh quotient $\widehat\lambda_{\rm R}=10.6528550954373$. Despite this close agreement in energy, the report records a nonzero defect for the fitted function, $\|(H-\widehat\lambda_{\rm R})\widehat u\|_2\simeq1.40\times10^{-6}$, for the quartic oscillator Hamiltonian $H$.

\subsection{Differences between recovered and reference eigenfunctions}
Table~\ref{tab:eigen} compares the selected formula with the reference eigenfunction in the same notation and with the same overall sign. For the linear Schr\"odinger and double-well problems we write the analytic eigenfunction represented by the converged Fourier reference in its equivalent Mathieu form. Let $h(x)=\exp(d^{-1}\sum_i\cos x_i)$ and $C_*=1/\rms(e^{-V})$. The double-well product $P(x)=\prod_{i=2}^{10} C_{0.2}(x_i)$ is common to both ten-dimensional states.

\begin{table}[!htb]
\centering
\caption{Selected eigenfunctions and their symbolic differences. Normalization factors are compared by their analytic definitions.}
\label{tab:eigen}
\normalsize
\renewcommand{\arraystretch}{1.18}
\begin{tabular*}{\linewidth}{@{\extracolsep{\fill}}llll@{}}
\toprule
Problem & Reference $u_*$ & Candidate $\widehat u$ & $\widehat u-u_*$ \\
\midrule
Fokker--Planck, 5D/10D & $C_* e^{-V}$ & $C_* e^{-V}$ & $0$ \\
Linear Schr., 5D/10D & $\prod_i F_{a_i}(x_i)$ & $\prod_i F_{a_i}(x_i)$ & $0$ \\
Nonlinear Schr., 5D/10D & $h(x)/c$ & $h(x)/c$ & $0$ \\
\addlinespace
Double well, 1D, ground & $C_5(x)$ & $C_5(x)$ & $0$ \\
Double well, 1D, excited & $S_5(x)$ & $S_5(x)$ & $0$ \\
Double well, 10D, ground & $C_{1.5}(x_1)P(x)$ & $C_{1.5}(x_1)P(x)$ & $0$ \\
Double well, 10D, excited & $S_{1.5}(x_1)P(x)$ & $S_{1.5}(x_1)P(x)$ & $0$ \\
\bottomrule
\end{tabular*}
\end{table}

The accompanying code for \citet{han2020solving} stores $c=1.104085531496$ in five dimensions and $c=1.0511402766738$ in ten dimensions. For the printed decimal constants, periodic integration gives $\mathbb{E}[u^2]=I_0(2/d)^d/c^2$, where $I_0$ is the modified Bessel function of order zero. With the analytic RMS evaluated for those printed constants, the excess over one is approximately $2.93\times10^{-13}$ in five dimensions and $3.59\times10^{-14}$ in ten. Thus the expression satisfies the equation with the stored potential, while exact unit normalization has a small rounding discrepancy. The zero difference from the code reference follows from using the same expression and constant.

For Fokker--Planck, both formulas fix the prefactor by unit RMS. The candidate reports also print decimal approximations to that factor. For nonlinear Schr\"odinger, both expressions use the same benchmark constant $c$. Replacing it in the reference alone with the exact normalizer $c_*=\rms(h)$ would leave $(c^{-1}-c_*^{-1})h(x)$ and would change the reference convention.

For the one-dimensional double-well ground state, candidate report 0003 compares Fourier truncations, records a sixth cosine coefficient of approximately $-6.20\times10^{-6}$, and retains the five-term polynomial $\widehat u_4=\sum_{n=0}^4 b_n\cos(2nx)$. Using the cosine expansion of the even Mathieu function \citep[Eq.~28.4.1]{wolf2009mathieu}, we write $C_5(x)=\sum_{n\geq0}a_n\cos(2nx)$ and obtain
\[
 \widehat u_4-C_5
 =\sum_{n=0}^4(b_n-a_n)\cos(2nx)-\sum_{n=5}^{\infty}a_n\cos(2nx).
\]
The largest term in this difference is the first omitted harmonic, approximately $+6.20\times10^{-6}\cos(10x)$. Among the retained modes the largest coefficient change is $b_4-a_4\simeq-2.35\times10^{-7}$, multiplying $\cos(8x)$. These values use the printed candidate coefficients and the Fourier expansion of the unit-RMS reference with positive constant term. The selected candidate for this case (0002) gives the full Mathieu function.

Appendix Table~\ref{tab:eigen-published} reports the numerical errors for the selected expressions and the published neural estimates.
The archive lacks the historical neural predictions and original validation coordinates needed to reevaluate the neural models on the same points. For the one-dimensional double well, \citet{han2020solving} plot the ground and first excited eigenfunctions without tabulating the corresponding errors. We mark those entries as unreported in Table~\ref{tab:eigen-published}. The published excited-state experiment also uses additional initialization information.

\section{Search Implementation}\label{app:search}
Each proposer--reviewer cycle adds one state to a tree rooted at the problem statement. A proposer that extends state $i$ receives the problem statement and the reports on the path from the root to $i$, in order, but not those of sibling branches. A child of the root therefore starts an independent line of inquiry, whereas a deeper child builds on the hypotheses, calculations, and criticism of its ancestors, so that competing structural explanations, such as a separable product and a non-separable correction, develop without being merged prematurely. Earlier states are not overwritten; a revision appears as a new descendant that inherits the record of its branch.

Cycles are scheduled by a progressive-widening Monte Carlo tree search; we use the implementation in AutoSR \citep{zhang2026autosr}. For a state $i$, let $C_i$ be its set of children, $N_i$ the number of completed proposer--reviewer cycles whose selected paths pass through $i$, and $O_i$ the number of cycles dispatched through $i$ that have not yet returned. A new child of $i$ may be created when
\begin{equation}
 |C_i| < k_{\mathrm{pw}}\max(N_i+O_i,1)^{\beta},
 \label{eq:pw}
\end{equation}
with $k_{\mathrm{pw}}>0$ and $0<\beta<1$, so that the number of alternatives considered at a state grows sublinearly with the evidence that the state is worth pursuing. Because raw review scores can differ in scale across problems, each score $s_i$ is converted to its empirical percentile among the set $V_t$ of states completed by step $t$,
\begin{equation}
 r_i(t)=\frac{10}{|V_t|}\sum_{\ell\in V_t}\mathbf 1[s_\ell\le s_i]\in(0,10],
 \label{eq:percentile}
\end{equation}
and $Q_j(t)$ denotes the mean percentile reward over the completed states in the subtree rooted at $j$. With an exploration constant $c_{\mathrm{ex}}>0$, when no new child is created, the search continues through the existing child that maximizes
\begin{equation}
 U_t(i,j)=Q_j(t)+c_{\mathrm{ex}}\sqrt{\frac{\log\max(N_i+O_i,1)}{N_j+O_j}}.
 \label{eq:uct}
\end{equation}
Counting in-flight cycles $O$ lets dispatched work influence selection before its review returns \citep{liu2020watch}. Each iteration traverses the tree from the root, applying \eqref{eq:pw} to decide whether to create a child and \eqref{eq:uct} otherwise, increments $O$ along the selected path, and dispatches a proposer--reviewer cycle. When the review returns, $O$ is decremented, $N$ is incremented, and the percentile rewards and subtree means are updated. The search ends when the budget is exhausted; in-flight cycles are completed and the states are archived as candidates with their full records. The runs reported here used the default values of this implementation, $k_{\mathrm{pw}}=1$, $\beta=0.5$, and $c_{\mathrm{ex}}=10$, with a budget of two or three cycles dispatched in parallel (Section~\ref{sec:selection}); with this budget every candidate is a child of the root.

\bibliographystyle{abbrvnat}
\bibliography{references}
\end{document}